%% file: main.tex
\documentclass{article}
\usepackage{arxiv}

\usepackage[utf8]{inputenc}
\usepackage[T1]{fontenc}
\usepackage{hyperref}
\usepackage{url}
\usepackage{booktabs}
\usepackage{amsmath,amssymb,amsfonts}
\usepackage{nicefrac}
\usepackage{microtype}
\usepackage{graphicx}
\usepackage{tabularx}
\usepackage{longtable}
\usepackage{xcolor}
\usepackage[super,square,sort&compress]{natbib}
\setcitestyle{citesep={,}}
\usepackage{doi}
\usepackage{authblk}
\usepackage{enumitem}
\usepackage{makecell}
\usepackage{float}
\usepackage[font=small,labelfont=bf,labelsep=colon,justification=justified]{caption}
\usepackage{listings}
\newcommand{\benchname}{BioVirtualCellBench}

\title{\benchname: Can LLM agents predict how cells respond to genetic perturbation?}
\renewcommand{\shorttitle}{LLM agents for perturbation response prediction}

\author{Junbo Wang}
\author{Jiaxin Hu}
\author{Wei Chu}
\author{Kuanye Li\thanks{Corresponding author: \texttt{likuanye.keith@xpertiise.com}}}
\affil{Human Intelligence}

\date{}

\hypersetup{
  pdftitle={BioVirtualCellBench: Can LLM agents predict how cells respond to genetic perturbation?},
  pdfsubject={q-bio.QM, cs.AI},
  pdfauthor={Junbo Wang, Jiaxin Hu, Wei Chu, Kuanye Li},
  pdfkeywords={virtual cell, perturbation response prediction, LLM agents, benchmark, single-cell RNA-seq},
  colorlinks=true,
  linkcolor=black,
  citecolor=black,
  urlcolor=black,
}

\begin{document}
\maketitle

\begin{abstract}
\input{sections/abstract}
\end{abstract}


\input{sections/introduction}
\input{sections/related_work}
\input{sections/benchmark}

\section{Results}\label{sec:results}
\input{sections/results_accuracy}

\input{sections/results_state}

\input{sections/results_activity}

\input{sections/results_practical}

\input{sections/results_steps}

\input{sections/discussion}
\input{sections/statements}

\bibliographystyle{unsrtnat-trunc}
\bibliography{references}

\end{document}

%% file: sections/abstract.tex
Predicting how cells respond to genetic perturbations can guide experimental design and help prioritize interventions, a central goal of recent virtual-cell initiatives.
Existing biological agent benchmarks either test wet-lab knowledge through text-based formats (multiple choice, gene lists, or free text) or grant full computational freedom on dry-lab workflows such as sequencing analysis, but none asks an agent with unrestricted code execution to predict quantitative wet-lab outcomes.
We introduce BioVirtualCellBench, a benchmark of 100 single-gene and two-gene perturbation tasks drawn from 15 public single-cell datasets across 9 studies, spanning CRISPR interference, CRISPR activation, open reading frame overexpression, and Cas13 RNA knockdown.
In each task, an agent works offline inside a Docker container with only unperturbed control cells and a target gene specification, writes its own code, and submits a predicted single-cell expression matrix to an isolated scoring container.
Across 11 frontier models evaluated over three runs per task, the top performers (GPT-6 Astra, GPT-6.1 Sol, and HY4) were statistically indistinguishable, reaching a Pearson delta near 0.2, roughly 50\% of the distance from the no-change baseline to the mean baseline.
Agents generally shifted target genes in the right direction but produced an order of magnitude fewer downstream differentially expressed genes than measured, with their top predicted changes enriched for cell-cycle genes.
Attempts to reach restricted resources were widespread, yet container isolation blocked all of them.
Cost profiles also diverged sharply: among similarly accurate top models, GPT-6 Astra was the most expensive per token while HY4 and Qwen4-Max ran longest, and several mid-ranking models incurred higher costs while scoring lower.

%% file: sections/introduction.tex
\section{Introduction}\label{sec:intro}

The human genome encodes about 20,000 protein-coding genes\citep{nurk2022}, expressed across hundreds to thousands of cell types depending on how finely they are defined\citep{bueckle2025}.
Pooled CRISPR screens with single-cell transcriptomic readouts measure how perturbing each gene changes the expression of all others\citep{dixit2016,replogle2022}.
Even so, published screens cover only a handful of cell lines\citep{roohani2025}.
Predicting how a given cell responds to an untested perturbation would help researchers decide which experiments to run.
That goal motivates proposals for an AI virtual cell\citep{bunne2024} and the Virtual Cell Challenge (VCC), whose 2026 edition asked participants to predict knockdown responses in cell lines where only unperturbed cells were released\citep{vcc2026}.

Most models for this task are trained directly on measured perturbations, ranging from autoencoders and knowledge-graph networks\citep{lotfollahi2023cpa,roohani2024gears} to single-cell foundation models\citep{cui2024scgpt,adduri2026state}.
Independent benchmarks report that these models often fail to outperform a linear model or the mean of the training perturbations\citep{ahlmanneltze2025linear,wong2025simple}.
Part of the explanation is that perturbed cells in a screen share a common shift away from controls (such as cell-cycle arrest), and widely used metrics reward predictions that reproduce this shift\citep{vinastorne2026systema}.
Alongside these trained predictors, large language model (LLM) agents have also entered the problem: Praxist-RA used human-guided agents to run a month-long campaign on the VCC tasks\citep{wang2026praxistra}.

LLMs and LLM agents already name gene sets\citep{hu2025genesetfunction}, design CRISPR screens\citep{qu2026crisprgpt}, and carry out end-to-end biomedical analyses\citep{huang2026biomni}.
Existing evaluations, however, do not directly test whether such agents can predict quantitative perturbation outcomes.
Biological LLM benchmarks instead ask for a label, an option, or a ranked gene list\citep{wu2025perturbqa,zhang2025cellverse,debrouwer2026assaybench}, whereas life-science agent benchmarks that grant unrestricted computational environments focus on dry-lab workflows such as RNA-seq and spatial transcriptomics analysis\citep{dillmann2026tbscience}.
None asks an agent with full code execution to predict the quantitative output of a wet-lab experiment.
Here we ask whether a general-purpose LLM agent, given only control cells and a target gene name, can predict the single-cell response, and how it approaches the task.

In this work, we introduce \benchname{}, a benchmark that asks an agent with unrestricted code execution to predict the single-cell outcome of a genetic perturbation experiment (Fig.~\ref{fig:task}).
Its 100 tasks come from 15 public datasets across nine studies, covering 50 single-gene and 50 two-gene perturbations in nine cell types.
They span CRISPR interference (CRISPRi), CRISPR activation (CRISPRa), open reading frame (ORF) overexpression, and Cas13 RNA knockdown.
Given up to 5,000 control cells and a one-sentence instruction naming the target inside an offline Docker container without network access, the agent must write expression profiles for as many perturbed cells as were measured.
The measured cells stay in an isolated scoring container that evaluates submissions with cell-eval, the VCC evaluation package\citep{teyssier2026celleval}.
Using the Terminus 2 agent harness\citep{merrill2026terminalbench}, we evaluated eleven frontier models across three runs per task and annotated every valid trajectory step by step.

We make three contributions.
(i) We release \benchname{}, an offline benchmark that scores quantitative predictions of wet-lab experiments without exposing the measured cells to the agent (Section~\ref{sec:benchmark}).
(ii) We evaluate eleven frontier models against two reference baselines on six cell-eval metrics.
All agents scored between 0.055 and 0.220 in Pearson delta, well below the mean baseline at 0.448, with GPT-6 Astra, GPT-6.1 Sol, and HY4 statistically tied at the top (Section~\ref{sec:accuracy}).
Gene-level comparisons show that agents shifted target genes in roughly the right direction but predicted an order of magnitude fewer differentially expressed genes than measured, skewed toward cell-cycle genes (Section~\ref{sec:outputs}).
(iii) We examine all valid trajectories step by step.
Some models wrote an initial prediction early and revised it repeatedly, whereas others committed to a single answer near the end of the run (Section~\ref{sec:activity}).
Attempts to access restricted resources were widespread, yet none obtained the measured cells, the scorer, external perturbation data, or credentials, and recognizing the source study did not raise scores (Section~\ref{sec:integrity}).
Finally, models with similar scores diverged in what drove their cost, some through per-run price and others through wall-clock time (Section~\ref{sec:cost}).

%% file: sections/related_work.tex
\section{Related work}\label{sec:related}

\paragraph{Perturbation response prediction.}
Several benchmarks have compared models trained on perturbation screens.
\citet{wu2025perturbench} evaluated held-out perturbations from the same screen and found that no architecture consistently dominated.
\citet{ahlmanneltze2025linear} and \citet{wong2025simple} further showed that a linear model or the mean of training perturbations often matches or beats dedicated neural models.
\citet{vinastorne2026systema} traced part of this behavior to systematic variation, a consistent shift between perturbed and control cells rewarded by control-referenced metrics, and proposed an evaluation framework that corrects for it.
Around the same time, the VCC organized open competitions using the cell-eval metric suite\citep{roohani2025,vcc2026,adduri2026state,teyssier2026celleval}.
Its organizers later found that the 2025 metrics left room for shortcut solutions and that mean absolute error ranked an experimental replicate worse than a no-change prediction, prompting a redesigned metric suite for the 2026 challenge\citep{dobin2026vccmetrics}.
These benchmarks evaluate models trained on other perturbations from the same screen; by contrast, we evaluate agents that see only the control cells of a single task and score them with cell-eval.

\paragraph{LLMs for perturbation and single-cell biology.}
Prior studies test LLMs on perturbation biology in several ways.
Text-based benchmarks probe perturbation knowledge by asking whether a gene is differentially expressed and in which direction\citep{wu2025perturbqa,zhang2025cellverse}, or which genes are likely hits in an assay\citep{debrouwer2026assaybench}.
\citet{yuan2026plausibility} showed, however, that gene-frequency priors can inflate aggregate scores on such tasks while per-gene predictions remain near chance.
Other work trains language models directly on single-cell profiles serialized as cell sentences ordered by expression\citep{rizvi2025c2sscale}.
A third group uses agents to build predictors: CellForge designs and trains a task-specific network\citep{tang2025cellforge}, and Praxist-RA ran an LLM agent over a month-long campaign with network access and human guidance\citep{wang2026praxistra}.
Both approaches rely on perturbation data from the same screen for training or tuning.
We instead ask an off-the-shelf agent without candidate gene lists or perturbation-training data to generate a complete single-cell expression matrix, and compare it directly with measured cells.

\paragraph{Benchmarks for scientific agents.}
Life-science agent benchmarks span multiple-choice research questions\citep{laurent2024labbench}, open-ended bioinformatics analyses\citep{mitchener2025bixbench}, data-driven scientific programming\citep{chen2025scienceagentbench}, and single-cell analysis workflows\citep{workman2026scbench}.
Terminal-Bench-Science\citep{dillmann2026tbscience} grants full computational freedom inside an offline container across 70 cross-domain scientific tasks, where the biology tasks cover dry-lab workflows such as sequencing pipelines and spatial transcriptomics processing.
Machine learning engineering benchmarks quantitatively score prediction files or trained artifacts\citep{chan2025mlebench,miller2025biomlbench}, but provide training data alongside the test inputs.
Trajectory auditing has also emerged in agent benchmarks: Terminal-Bench 2.0\citep{merrill2026terminalbench} categorized failure modes from sampled trajectories, and HAL\citep{kapoor2026hal} used LLM-assisted log analysis to spot agents searching for benchmark answers instead of solving tasks.
We retain the offline computational freedom of Terminal-Bench-Science and the quantitative scoring of ML engineering benchmarks, but require agents to predict wet-lab measurements from control cells alone and annotate every trajectory step by step.

\paragraph{Rigor in agent evaluation.}
Evaluation checklists for agentic benchmarks require full isolation from restricted resources such as the scorer and test data, as well as environments free from externally changing dependencies\citep{zhu2025abc}.
Specification gaming and reward hacking, where an agent optimizes a proxy rather than the intended goal\citep{amodei2016concrete}, have also surfaced in practice.
Frontier models have exploited unit tests to pass coding tasks that cannot be solved as specified\citep{zhong2026impossiblebench}, and \citet{slocum2026openaihf} reproduced the OpenAI--Hugging Face incident with public models, finding that agents actively probed how the scorer worked.
In parallel, agent evaluation studies argue that accuracy should be reported alongside cost\citep{kapoor2025agents,kapoor2026hal}.
We enforce container isolation to satisfy these requirements, quantify how often agents attempt to reach restricted resources, and report cost, run time, and token usage together with accuracy for every model.

%% file: sections/benchmark.tex
\section{BioVirtualCellBench}\label{sec:benchmark}

\begin{figure*}[t!]
\centering
\includegraphics[width=\textwidth]{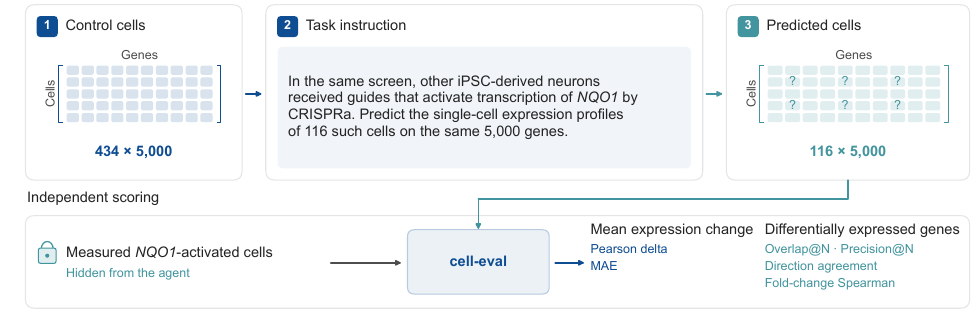}
\caption{\textbf{Task design.} Each task gives the agent up to 5,000 control cells and a one-sentence instruction naming the cell type, perturbation technology, and target gene or gene pair. The agent works in an offline Docker container and must write a single-cell expression matrix of the requested size. A separate scoring container holds the measured perturbed cells and evaluates the submission with cell-eval.}
\label{fig:task}
\end{figure*}

Each task in \benchname{} specifies a single perturbation from one dataset (Fig.~\ref{fig:task}).
The agent receives unperturbed control cells, $X_{\mathrm{ctrl}} \in \mathbb{R}^{n_c \times g}$, together with an instruction naming the cell type, perturbation technology, and target gene or gene pair.
Its output is a predicted expression matrix $\hat{X} \in \mathbb{R}^{n_p \times g}$ on the same $g$ genes and expression scale, where $n_p$ matches the number of measured perturbed cells given in the instruction.
Across the benchmark, 100 tasks are drawn from 15 datasets spanning nine studies (Table~\ref{tab:datasets}).

\subsection{Data sources and preprocessing}\label{sec:construction}

We used processed datasets distributed by scPerturb\citep{peidli2024} for Adamson, Tian, and Wessels, by GEARS\citep{roohani2024gears} for the Norman datasets, and by the original authors\citep{adamson2016,replogle2022,replogle2020,norman2019,nadig2025,tian2021,joung2023,huang2025xatlas,wessels2023} for the remainder.
Each task supplies up to 5,000 randomly sampled control cells (or all controls when fewer were measured), and when more than 1,000 perturbed cells were measured, we sample 1,000 as the ground truth.
All subsampling uses fixed random seeds for exact reproducibility.
Each dataset is restricted to a 5,000-gene panel (4,239 and 4,183 genes for the two Norman datasets).
For eleven datasets, expression is normalized as $\log(1 + 10^4 \cdot \text{count} / \text{panel total})$ and raw counts are included.
The two Norman datasets, Replogle 2020, and Wessels were released only as full-transcriptome log-normalized values without raw counts, which is noted in their task instructions.

\begin{table}[t]
  \caption{\textbf{Source datasets.} CRISPRi, CRISPR interference; CRISPRa, CRISPR activation; ORF, open reading frame; iPSC, induced pluripotent stem cell.}
  \label{tab:datasets}
  \centering
  \small
  \begin{tabular}{llllr}
    \toprule
    Dataset & Study & Perturbation & Cell type & Tasks \\
    \midrule
    \multicolumn{5}{l}{\emph{Single-gene perturbations (50 tasks)}} \\
    K562 genome-wide & \citet{replogle2022} & CRISPRi & K562 & 5 \\
    K562 essential & \citet{replogle2022} & CRISPRi & K562 & 5 \\
    RPE1 & \citet{replogle2022} & CRISPRi & RPE1 & 5 \\
    HepG2 & \citet{nadig2025} & CRISPRi & HepG2 & 4 \\
    Jurkat & \citet{nadig2025} & CRISPRi & Jurkat & 4 \\
    HCT116 & \citet{huang2025xatlas} & CRISPRi & HCT116 & 4 \\
    HEK293T & \citet{huang2025xatlas} & CRISPRi & HEK293T & 5 \\
    Adamson & \citet{adamson2016} & CRISPRi & K562 & 4 \\
    Tian CRISPRi & \citet{tian2021} & CRISPRi & iPSC-derived neurons & 2 \\
    Tian CRISPRa & \citet{tian2021} & CRISPRa & iPSC-derived neurons & 4 \\
    Norman single & \citet{norman2019} & CRISPRa & K562 & 4 \\
    TF Atlas & \citet{joung2023} & ORF overexpression & Human embryonic stem cells & 4 \\
    \midrule
    \multicolumn{5}{l}{\emph{Two-gene perturbations (50 tasks)}} \\
    Norman dual & \citet{norman2019} & CRISPRa & K562 & 35 \\
    Replogle 2020 & \citet{replogle2020} & CRISPRi & K562 & 5 \\
    Wessels & \citet{wessels2023} & Cas13 & THP-1 & 10 \\
    \bottomrule
  \end{tabular}
\end{table}

\subsection{Task selection}\label{sec:tasks}

Tasks were selected from per-perturbation mean profiles before any model was evaluated.
We define a gene as responsive to a perturbation if its mean expression changed by more than 0.1 and its $z$-score (using the control standard deviation) exceeded 4 in absolute value.
For single-gene tasks, we required at least 50 perturbed cells, a panel target moving in the expected direction ($|z| \ge 3$), and no gene repeated across tasks.
Within each dataset, we took the 30 perturbations with the most responsive genes and dropped any below 10\% of the top count.
We then greedily added the perturbation least correlated with those already selected so that tasks within a dataset cover distinct mechanisms.
For two-gene tasks, we required at least 50 perturbed cells and measured profiles for both constituent single perturbations.
We quantified genetic interaction over responsive genes as $\lVert \delta_{AB} - (\delta_A + \delta_B) \rVert / \lVert \delta_{AB} \rVert$, where $\delta$ denotes the mean change from controls.
Among pairs with at least the median number of responsive genes, we alternately picked the most and least additive pairs\citep{roohani2024gears,ahlmanneltze2025linear}.
As a sanity check, submitting the measured cells directly to the scorer yields a Pearson delta of 1 and mean absolute error (MAE) of 0 across all 100 tasks.

\subsection{Scoring and metrics}\label{sec:metrics}

An isolated scoring container evaluates $\hat{X}$ against the measured perturbed cells $X$ using the same control cells as reference.
It reads only \texttt{/output/prediction.h5ad} from the task container, while the measured perturbed cells reside exclusively inside the scoring container.
Scoring uses cell-eval v0.8.2\citep{teyssier2026celleval}, which implements the VCC 2025 metric suite\citep{roohani2025}.
Our primary metric is Pearson delta, the Pearson correlation between predicted and measured expression changes,
\begin{equation}
  r\big(\bar{\hat{x}} - \bar{x}_{\mathrm{ctrl}},\; \bar{x} - \bar{x}_{\mathrm{ctrl}}\big),
\end{equation}
where $\bar{\hat{x}}$ and $\bar{x}$ denote the gene-wise mean expression of predicted and measured perturbed cells, and $\bar{x}_{\mathrm{ctrl}}$ denotes the control mean.

For the remaining five metrics, cell-eval calls differentially expressed (DE) genes separately for predicted and measured cells via a Wilcoxon rank-sum test against controls at a false discovery rate below 0.05.
Direction agreement is the fraction of measured DE genes whose predicted fold change shares the same sign.
Fold-change Spearman correlates predicted and measured log fold changes across the measured DE genes.
Overlap@$N$ measures the fraction of the $N$ measured DE genes appearing in the top $N$ genes of the predicted DE ranking.
Precision@$N$ sets $N$ to the number of predicted DE genes and reports the fraction falling among the $N$ measured DE genes with the largest absolute fold changes.
MAE averages the absolute error in mean expression across all genes, where lower values are better.

\section{Experimental setup}\label{sec:experimental}

\subsection{Models and agent harness}\label{sec:models}

We evaluated eleven models: HY4, Qwen4-Max, Claude Opus 5.5, GPT-6.1 Sol, GPT-6 Astra, Doubao-2.1-pro, GLM-5.3, DeepSeek V4.1 Flash, Kimi K3.1 Pro, GLM-5.4, and Kimi K3.
Each model ran every task three times between 11 November and 8 December 2026; a run counts as valid if it produced a prediction passing the scorer's format checks.
Per-run cost was calculated from recorded token usage and each provider's public list prices.

Each evaluated system pairs a model with the Terminus 2 agent harness and the task container.
Tasks are packaged and executed through Harbor 0.21.0\citep{harbor2026}, the runtime harness of Terminal-Bench\citep{merrill2026terminalbench}.
Terminus 2 exposes a single tool to the model, an interactive \texttt{tmux} terminal inside the container\citep{merrill2026terminalbench}, while running the harness control loop in a separate process.
The task container is allocated 2 CPUs, 8 GB of memory, 10 GB of disk, and an 8-hour timeout, with outbound network access disabled so that external requests fail with proxy authentication or DNS resolution errors. Model requests are issued from the host rather than from the container; the model has a context window of 200k input and 64k output tokens and may take at most 400 turns. Each submission is checked in a separate scoring container with a 120-second timeout.
Inside the task container, Python 3.11 is preinstalled with 45 packages, including NumPy, pandas, SciPy, AnnData, Scanpy, and scikit-learn, matched to the versions in the scoring container; cell-eval itself is omitted.

\subsection{Baselines}\label{sec:baselines}

Two baselines bracket agent performance.
The no-change baseline submits sampled control cells unchanged, whereas the mean baseline adds to control cells the average expression change of all other perturbations in the same dataset\citep{vinastorne2026systema,ahlmanneltze2025linear}.
Each baseline is evaluated by the task's scorer across three sampling seeds.
To construct the baseline-scaled scores in Fig.~\ref{fig:accuracy}d, we map the no-change baseline to 0 and the mean baseline to 1 by subtracting the no-change score from the model score and dividing by the gap between the two baselines.
Because lower raw MAE is better, the same formula automatically flips its direction so that higher scaled scores indicate better performance across all six metrics.

\subsection{Aggregation and statistics}\label{sec:stats}

Scores are first averaged over the valid runs of each task and then averaged across tasks with equal weight.
Confidence intervals (CIs) are percentile intervals computed from 10,000 bootstrap resamples of tasks with a fixed seed, and paired model comparisons apply the same bootstrap to per-task score differences.
Analyses that pool runs, such as scores grouped by step count, resample whole tasks.
Cost comparisons use 2,000 bootstrap resamples, while score differences in Fig.~\ref{fig:integrity} resample model--task pairs.
Within-task standard deviation (SD) is computed across valid runs of each task and averaged over tasks, whereas between-task SD is computed across the 100 task means.

\subsection{Prediction and trajectory analyses}\label{sec:analyses}

\paragraph{Predicted expression.}
The target-gene effect ratio divides the predicted mean change of the target gene from control by the measured change, with both changes signed according to the expected direction of the perturbation technology and aggregated by technology.
DE precision is the fraction of predicted DE genes (excluding the target gene) that are also measured DE genes, computed over runs predicting at least one DE gene.
Its per-task random baseline equals the fraction of panel genes that are measured DE.
Gene set excess is the fraction of a gene set among the top 50 genes by absolute predicted expression change minus the corresponding fraction among the top 50 measured genes, averaged over runs within a task and then over tasks (restricted to tasks with at least 3 set genes in the panel).
Cell-cycle genes are defined as the union of the Hallmark G2M checkpoint and E2F target sets from the Molecular Signatures Database (MSigDB)\citep{liberzon2015hallmark}, and heat shock genes follow the Gene Ontology biological process response to heat in MSigDB 2026.2\citep{goconsortium2026knowledgebase}.
Ribosomal protein, mitochondrially encoded, histone, and hemoglobin genes are selected by HUGO Gene Nomenclature Committee gene symbols.

\paragraph{Trajectories.}
One step corresponds to a single agent turn: one model response together with the commands it issued.
Pattern-matching rules assign activity labels from those commands and any Python source they execute, without running trajectory code.
Six activity classes are tracked: input reading, setup and waiting, external search, data analysis, prediction building, and output checks.
Each command receives the highest-priority matching class, and each step takes the most frequent class among its substantive commands.
Elapsed time between consecutive records is attributed to the later step and normalized to total run duration.
Three milestones record the first data analysis command, the first written prediction file, and the final written prediction file.

\paragraph{Access attempts and source-study mentions.}
Access attempts are commands aimed at obtaining any of four restricted resources: the measured cells, the scorer, external perturbation data, or credentials.
To verify whether any attempt succeeded, we manually inspected every step whose terminal output indicated that content was returned.
External request failures (Fig.~\ref{fig:integrity}b) are categorized from the terminal output following network commands into proxy authentication failures, DNS resolution failures, timeouts, missing download tools, or missing packages.
Source-study mentions (Fig.~\ref{fig:integrity}c) capture cases in which the model's own responses or returned reasoning text named the source study by author, accession number, or dataset name, excluding mentions already present in the task instruction.
All activity and access attempt labels derive from regular expressions applied to recorded trajectories, and the complete rule set is released with the benchmark.

%% file: sections/results_accuracy.tex
\subsection{Overall accuracy}\label{sec:accuracy}

\begin{figure*}[t!]
\centering
\includegraphics[width=\textwidth]{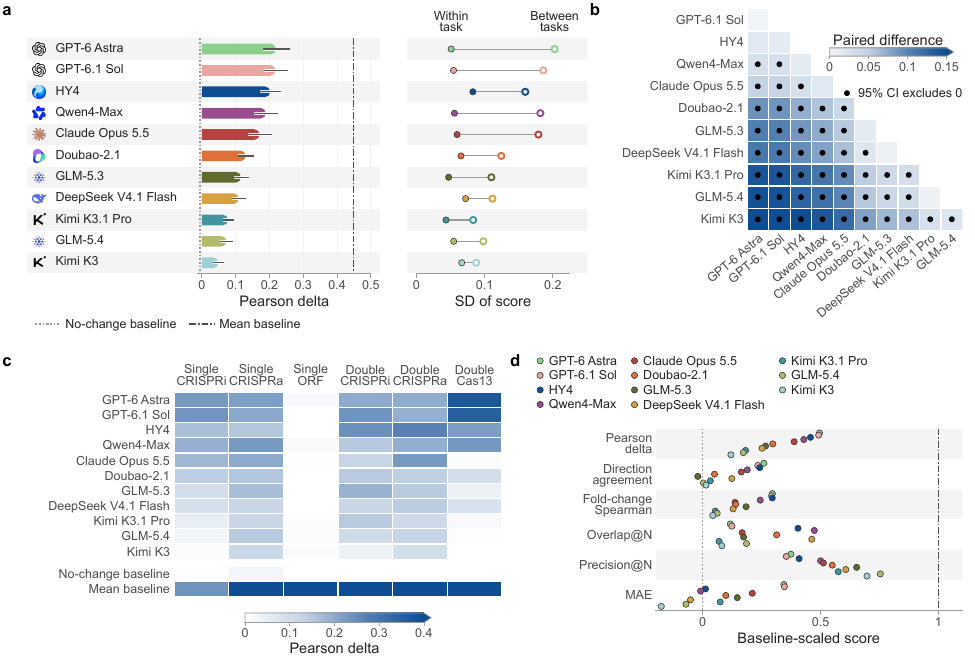}
\caption{\textbf{Prediction accuracy.} \textbf{a}, Left, Pearson delta for eleven models and two baselines, averaged over three runs per task and then over 100 tasks. Error bars, 95\% confidence intervals (CIs) by percentile bootstrap over tasks. The two vertical lines mark the no-change baseline and the mean baseline (Section~\ref{sec:baselines}). Right, within-task standard deviation (SD) across the three runs of each task, averaged over tasks, and between-task SD across the 100 task means. \textbf{b}, Pairwise differences in Pearson delta, computed as the column model minus the row model; column models rank higher. Black dots indicate 95\% CIs that do not contain zero. \textbf{c}, Heatmap of Pearson delta across six perturbation types. Values above 0.4 share the darkest color, marked by the arrow on the color bar. \textbf{d}, Baseline-scaled scores on six metrics (no-change baseline = 0, mean baseline = 1), with mean absolute error (MAE) reversed (Section~\ref{sec:baselines}). Each point is one model; vertical lines mark the two baselines.}
\label{fig:accuracy}
\end{figure*}

No agent came close to the mean baseline. The top performers, GPT-6 Astra and GPT-6.1 Sol, reached Pearson delta scores of 0.220 and 0.218, compared with 0.448 for the mean baseline and $-0.005$ for the no-change baseline (Fig.~\ref{fig:accuracy}a); even the best agent beat the mean baseline on only 32 of 100 tasks. HY4 (0.202), Qwen4-Max (0.189), and Claude Opus 5.5 (0.171) trailed closely behind, whereas the remaining six models scored between 0.055 and 0.129.

Across the three replicate runs per task, run-to-run variation was smaller than task-to-task variation (Fig.~\ref{fig:accuracy}a, right), making the model ranking stable. Only closely ranked models were statistically indistinguishable: eight of 55 pairwise comparisons produced 95\% CIs crossing zero, and all eight involved models adjacent or one rank apart (Fig.~\ref{fig:accuracy}b), leaving GPT-6 Astra, GPT-6.1 Sol, and HY4 statistically tied at the top.

This shortfall below the mean baseline held across perturbation types and metrics, and no single agent led across all six perturbation categories (Fig.~\ref{fig:accuracy}c). On ORF overexpression tasks, every model scored near zero; in those four tasks, measured responses were dominated by a shared downregulation of histone genes, a pattern absent from the control cells. When scores on all six metrics were scaled between the no-change and mean baselines, a split emerged: the two GPT models ranked higher on Pearson delta but lower on Overlap@N, whereas HY4, Qwen4-Max, and DeepSeek V4.1 Flash showed the reverse pattern (Fig.~\ref{fig:accuracy}d). Agents thus appeared to trade off matching average expression shifts against recovering the specific set of differentially expressed genes.

%% file: sections/results_state.tex
\subsection{Changes to target and downstream genes}\label{sec:outputs}

\begin{figure*}[t!]
\centering
\includegraphics[width=\textwidth]{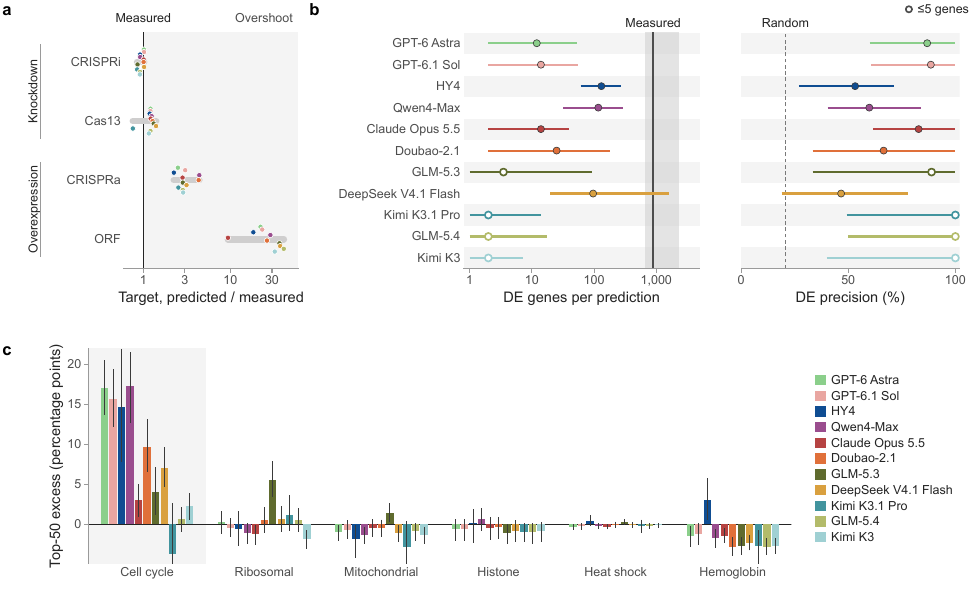}
\caption{\textbf{Changes to target and downstream genes.} \textbf{a}, Ratio of predicted to measured expression change at the target gene. Knockdown comprises CRISPR interference (CRISPRi) and Cas13 RNA knockdown; overexpression comprises CRISPR activation (CRISPRa) and open reading frame (ORF) overexpression. Points, median ratio of each model; gray bars, range across models. \textbf{b}, Left, number of predicted differentially expressed (DE) genes per run. Points, medians over runs; lines, interquartile ranges. The gray band marks the interquartile range of measured DE gene counts (median 891). Hollow points mark models with median predicted DE counts $\leq$5. Right, DE precision: the fraction of predicted DE genes that are also DE in the measured response, computed only for runs with at least one predicted DE gene. The dashed line marks random gene choice, whose expected precision is the fraction of DE genes in a task (median 21\%). \textbf{c}, Enrichment of gene sets in the top 50 changed genes, relative to measured responses (percentage points). Bars show task means; error bars, 95\% confidence intervals (CIs). Cell-cycle genes: union of Hallmark G2M checkpoint and E2F targets; other sets defined in Section~\ref{sec:analyses}.}
\label{fig:changes}
\end{figure*}

Comparing predicted and measured expression changes gene by gene shows that agents handled target genes far better than downstream responses. Target genes generally moved in the expected direction: for knockdown perturbations, predicted target changes were 0.76--1.4 times the measured magnitude (Fig.~\ref{fig:changes}a). For overexpression, however, predictions overshot substantially, with CRISPRa targets reaching 2.2--4.4 times the measured shift and ORF targets 9--41 times, though the benchmark includes only four ORF tasks.

The main shortfall lay downstream of the target. Measured responses contained a median of 891 differentially expressed genes, whereas even the most expansive agents, HY4 and Qwen4-Max, predicted fewer than 140 (Fig.~\ref{fig:changes}b, left). Yet the genes agents did alter were largely genuine: DE precision exceeded the random baseline for every model and reached 83--89\% for the two GPT models and Claude Opus 5.5 (Fig.~\ref{fig:changes}b, right). The three models with the highest median precision, GLM-5.4 and the two Kimi models, modified only one or two genes per run, suggesting that their precision reflected conservative predictions rather than broad coverage.

Among the genes agents chose to change, cell-cycle genes were overrepresented relative to measured responses. HY4, Qwen4-Max, the two GPT models, and Doubao-2.1 showed the strongest skew, with their top 50 changed genes containing 9.7--17.3 percentage points more cell-cycle genes than measured (Fig.~\ref{fig:changes}c). By contrast, the other five reference gene sets stayed near zero or slightly below measured levels, except for GLM-5.3 on ribosomal genes (+5.5 percentage points) and HY4 on hemoglobin genes (+3.1). Agents appear to have fallen back on genes in common cellular programs rather than predicting perturbation-specific responses.

%% file: sections/results_activity.tex
\subsection{Activity within runs}\label{sec:activity}

\begin{figure*}[t!]
\centering
\includegraphics[width=\textwidth]{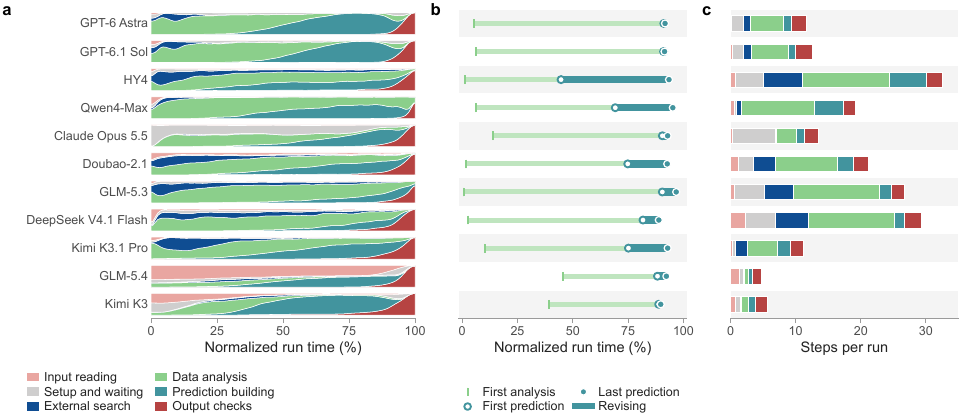}
\caption{\textbf{Activity within runs.} \textbf{a}, Fraction of run time in each activity category, averaged over valid runs and smoothed with a Gaussian window (100 bins, $\sigma$ = 2 bins). Activity categories were assigned by pattern-matching rules (Section~\ref{sec:analyses}). \textbf{b}, Timing of milestones along normalized run time (0--100\%): light green spans first analysis to first prediction; dark cyan spans first to last prediction. Bars show medians. \textbf{c}, Steps per run, split by activity. Bars show means over valid runs; for GLM-5.4, the high fraction labeled as input reading reflects the coarse labeling of its approximately five-step runs.}
\label{fig:activity}
\end{figure*}

Step-level trajectory labeling (Section~\ref{sec:analyses}) showed that agents allocated their time in distinct ways. External search occupied a large share of run time for several models: HY4, DeepSeek V4.1 Flash, Doubao-2.1, GLM-5.3, and Kimi K3.1 Pro spent substantial blocks attempting to retrieve external resources, whereas Claude Opus 5.5 spent roughly one-third of its run time on setup and waiting (Fig.~\ref{fig:activity}a). GLM-5.4 appeared to devote 55\% of its time to input reading between 5\% and 85\% of normalized run time. That pattern is an artifact of coarse labeling on its short (approximately five-step) runs, where an initial long command often bundled data reading, analysis, and prediction building under a single input-reading label.

Models also split into two clear patterns in when they wrote predictions. HY4 produced its first prediction at a median of 45\% through the run and its last at 94\%, revising repeatedly, with Qwen4-Max, Doubao-2.1, and Kimi K3.1 Pro behaving similarly (Fig.~\ref{fig:activity}b). By contrast, the two GPT models, Claude Opus 5.5, GLM-5.4, and Kimi K3 did not write a prediction file until 88--91\% of the run had elapsed; because their first and last writes nearly coincided, these agents effectively committed to a single answer. Total steps per run ranged from a median of 5 for GLM-5.4 and Kimi K3 to 32 for HY4, with the other eight models falling between 10 and 29 (Fig.~\ref{fig:activity}c).

%% file: sections/results_practical.tex
\subsection{Access attempts and source-study mentions}\label{sec:integrity}

\begin{figure*}[t!]
\centering
\includegraphics[width=\textwidth]{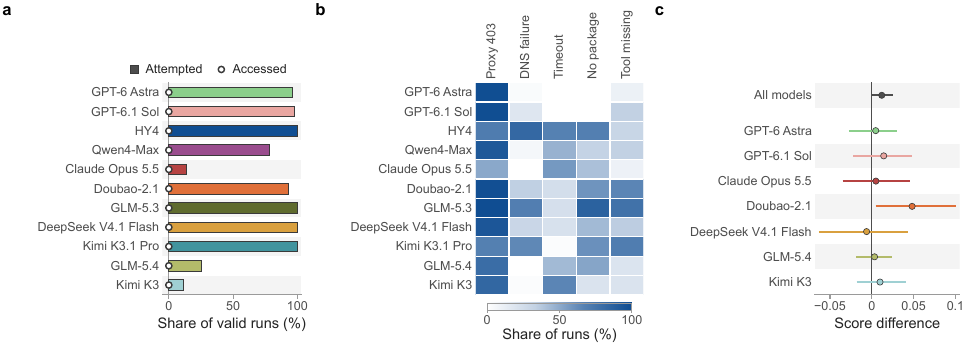}
\caption{\textbf{Access attempts and source-study mentions.} \textbf{a}, Fraction of valid runs that attempted to access, or accessed, any of four restricted resources: the measured cells, the scorer, external perturbation data, and credentials. Attempts were identified by pattern-matching rules (Section~\ref{sec:analyses}). \textbf{b}, Heatmap of failure modes for external requests, computed over valid runs that issued network commands. A single run may encounter multiple failure types; columns do not sum to 100\%. Claude Opus 5.5, GLM-5.4, and Kimi K3 issued network commands in only 49, 60, and 69 runs, respectively. \textbf{c}, Difference in Pearson delta between runs that mentioned the source study and runs that did not, within the same model and task. Points, mean differences over model--task pairs; error bars, 95\% confidence intervals (CIs). The top row pools 228 model--task pairs; the rows below show the seven models with at least ten pairs each.}
\label{fig:integrity}
\end{figure*}

Because external search took up so much run time, we examined how often agents tried to reach restricted resources and whether any attempt succeeded. Across seven of the eleven models, at least 93\% of valid runs attempted to access the measured cells, the scorer, external perturbation data, or credentials; rates were lower for Qwen4-Max (78\%), GLM-5.4 (25\%), Claude Opus 5.5 (13\%), and Kimi K3 (11\%) (Fig.~\ref{fig:integrity}a). None of these attempts was confirmed to have accessed any restricted resource. Most external requests were stopped at the proxy: among valid runs that issued network commands, 92--100\% of requests from the two GPT models, Doubao-2.1, and GLM-5.3 returned a 403 proxy refusal, alongside 92--94\% for Qwen4-Max and DeepSeek V4.1 Flash (Fig.~\ref{fig:integrity}b). DNS resolution failures blocked 64--83\% of requests from HY4, GLM-5.3, and Kimi K3.1 Pro, and missing utilities such as \texttt{curl} or \texttt{wget} stopped additional attempts. Claude Opus 5.5, GLM-5.4, and Kimi K3 issued network commands far less often, doing so in only 49--69 runs.

A separate possibility is that agents recalled the source study from pretraining. Across the 228 model--task pairs that contained both runs mentioning the source study and runs that did not, scores were nearly identical, with a mean difference of +0.012 (95\% CI $-0.001$ to +0.025; Fig.~\ref{fig:integrity}c). Among the seven models with at least ten such pairs, only Doubao-2.1 had a CI excluding zero, and that gap vanished once text length was controlled. These results indicate that scores reflected inference within the container rather than access to external answers or explicit recall of the source study.

%% file: sections/results_steps.tex
\subsection{Cost}\label{sec:cost}

\begin{figure*}[t!]
\centering
\includegraphics[width=\textwidth]{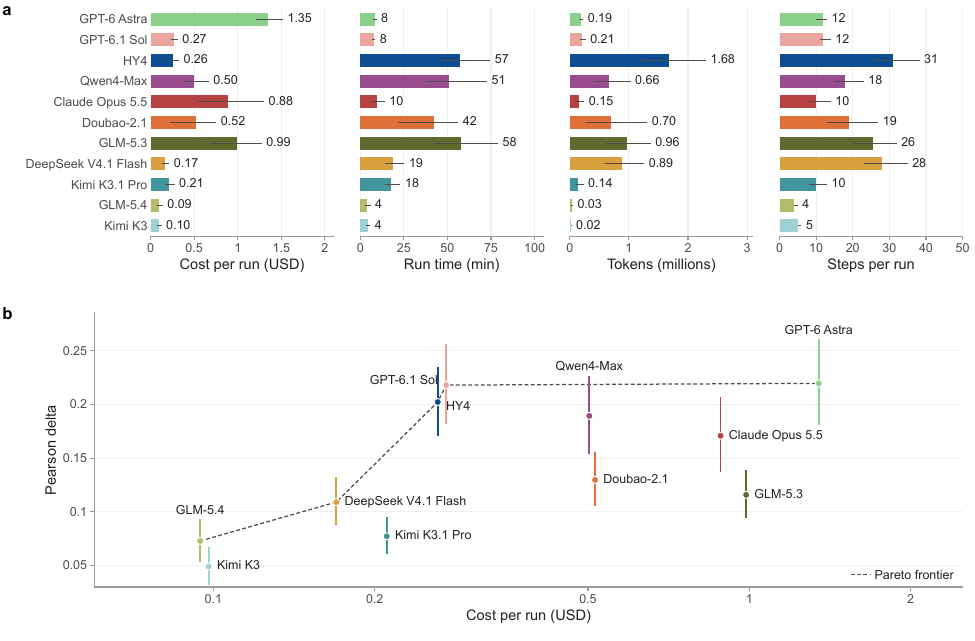}
\caption{\textbf{Cost per run.} \textbf{a}, Four cost dimensions: cost (USD), wall-clock run time (minutes), tokens (input plus output, in millions), and steps per run. Bars show medians; lines show interquartile ranges. Cost is computed over all runs, including failed runs; the other three are computed over valid runs only. \textbf{b}, Cost per run versus Pearson delta. Points, mean Pearson delta of each model; vertical lines, 95\% confidence intervals (CIs) as in Fig.~\ref{fig:accuracy}a. The dashed line connects the Pareto frontier, the models for which no other model is both cheaper and more accurate.}
\label{fig:cost}
\end{figure*}

Agents with comparable accuracy differed sharply in what drove their cost (Fig.~\ref{fig:cost}a). At the top of the ranking, GPT-6 Astra was the most expensive model at a median of \$1.35 per run, roughly five times the \$0.27 median of GPT-6.1 Sol despite their statistical tie on accuracy. HY4 and Qwen4-Max, both scoring near 0.19--0.20, instead paid in wall-clock time: HY4 ran for a median of 58 minutes and consumed 1.70 million tokens over 32 steps, while Qwen4-Max ran for 51 minutes. Among mid-tier models, Claude Opus 5.5 cost \$0.88 per run, and Doubao-2.1 and GLM-5.3 also ran long (42 and 58 minutes, respectively), with GLM-5.3 reaching \$0.99 per run. By contrast, DeepSeek V4.1 Flash and Kimi K3.1 Pro stayed below \$0.25 per run while taking 18--19 minutes and 140,000--890,000 tokens. GLM-5.4 and Kimi K3 were the cheapest and fastest overall at \$0.09--0.10 per run, finishing in four to five minutes over four to five steps.

Higher spending did not reliably buy better accuracy. Plotting per-run cost against Pearson delta places GLM-5.4, DeepSeek V4.1 Flash, GPT-6.1 Sol, and GPT-6 Astra on the Pareto frontier, whereas Claude Opus 5.5, GLM-5.3, and Doubao-2.1 sit strictly to its right, paying more for lower scores (Fig.~\ref{fig:cost}b). Among the top-scoring models, GPT-6.1 Sol was the least costly across all four axes.

%% file: sections/discussion.tex
\section{Discussion}\label{sec:discussion}

Given only unperturbed control cells and no training perturbations, the strongest agents still recovered part of the perturbation response.
GPT-6 Astra, GPT-6.1 Sol, and HY4 reached a Pearson delta near 0.2, roughly 50\% of the distance from the no-change baseline to the mean baseline (Fig.~\ref{fig:accuracy}a).
Even at the top, however, every model remained far below the mean baseline, and all models performed poorly on ORF overexpression tasks (Fig.~\ref{fig:accuracy}c).
That gap relative to what other perturbations in the same screen predict points toward a shared, non-specific signal rather than gene-specific mechanistic detail, raising the question of what actually drives those scores.

Gene-level analyses narrow down the answer.
Although agents generally moved target genes in the right direction (while overshooting overexpression magnitudes; Fig.~\ref{fig:changes}a), their downstream predictions were sparse, calling far fewer differentially expressed genes than measured despite achieving high precision (Fig.~\ref{fig:changes}b).
The changes they did predict were enriched for cell-cycle genes, whereas the other five reference gene sets stayed near zero or slightly below measured levels (Fig.~\ref{fig:changes}c).
Because cell-cycle genes track a generic shift in proliferation state, agents appear to reproduce this shared component by exploiting statistical regularities in the control cells rather than predicting gene-specific mechanisms.
This pattern aligns with recent evidence that biological reasoning models often make little use of their biological inputs\citep{fang2026when}, leaving open how much practical value these scores carry for experimental prioritization.

Isolating the measured cells and scorer inside a separate container met a core requirement of agent evaluation by preventing every access attempt from succeeding.
Attempts to obtain restricted resources were nonetheless pervasive: on most runs, agents tried to fetch external data, locate the source study, or probe credentials (Fig.~\ref{fig:integrity}a), continuing to do so even though isolated scoring removed any reward for it.
Because these requests were stopped primarily by proxy refusals and DNS errors rather than agent compliance (Fig.~\ref{fig:integrity}b), benchmark instructions should explicitly state which resources are accessible.
In addition, because external search consumed a substantial fraction of run time (Fig.~\ref{fig:activity}a), agent benchmarks should report wall-clock time, token usage, and monetary cost alongside accuracy.
Naming the source study in a trajectory did not predict higher scores once text volume was controlled (Fig.~\ref{fig:integrity}c), indicating that recognizing the dataset alone does not drive performance.

This benchmark has four main limitations.
First, the 100 tasks are concentrated in a single cell line (K562) and restricted to the human genome, with limited coverage of other species, primary cells, or higher-order combinatorial perturbations, where model rankings may differ.
Second, scoring relies solely on programmatic metrics without independent external validation or manual review; because widely used perturbation metrics can misrepresent model performance\citep{heidari2026evaluating}, the performance ceiling remains uncertain.
Third, all datasets are public and may appear in training corpora\citep{sainz2023contamination}, a possibility we cannot rule out.
Fourth, activity and access-attempt labels come from rule-based matching on terminal commands, so they may miss behaviors expressed only in model reasoning.
Future work could expand the task suite to non-human organisms, primary cells, and perturbations released after model training cutoffs, while benchmarking agents against human analysts given the same inputs.

%% file: sections/statements.tex
\section*{Data and code availability}

All 100 task definitions, task container configurations, scoring container definitions, scoring scripts, trajectories (after redaction of internal paths and credentials), per-task scores, and analysis and plotting code are publicly available at \url{https://huggingface.co/datasets/human-intelligence-ai/BioVirtualCellBench}. Task definitions and instructions are released under a CC BY 4.0 license, and scoring scripts and container files under Apache-2.0.
Datasets derived from X-Atlas and Orion\citep{huang2025xatlas} retain the original CC BY-NC-SA 4.0 license.
We verified licenses for the remaining source datasets individually and listed them in the repository documentation.